\documentclass[conference]{IEEEtran}
\usepackage{times}

\usepackage[numbers]{natbib}
\usepackage{multicol}
\usepackage[bookmarks=true]{hyperref}
\usepackage{graphicx}

\hypersetup{pdftitle={Bounded Reflexes Below the Policy: Robust Grasping with Less Motor Heat}, pdfauthor={}, pdfsubject={}, pdfkeywords={}}
\pdftrailerid{}
\begin{document}

\title{Bounded Reflexes Below the Policy:\\
Robust Grasping with Less Motor Heat}

\author{
\IEEEauthorblockN{
Zhaohui Yang\IEEEauthorrefmark{1},
Baoyi Huang\IEEEauthorrefmark{1}
}
\IEEEauthorblockA{\IEEEauthorrefmark{1}
Carey Business School, Johns Hopkins University\\
Baltimore, MD, USA\\
zyang169@jh.edu\\
bhuang51@jh.edu
}
}
\maketitle

\begin{abstract}
Robustness to slip, load changes and actuator faults in dexterous manipulation is usually bought
inside the policy: by randomizing over disturbances during training, or by squeezing harder. We
argue that it belongs below the policy, in a reflex layer whose authority is explicitly
bounded, and that it is cheaper there. The policy states intent only: a reference posture, a
base grip force and a pose tolerance. Identical local units, one per finger, correct contact
at 1~kHz under three bounds. A correction must not change the intended object motion. It is
answered by the units physically coupled to the disturbance and by no others, within budgets
derived from the contact structure. A third bound, slow adaptation inside fixed limits, is
designed and not yet built. We state three hypotheses with the tests that could refute them
and report pre-registered simulation experiments on a 16-joint hand, each run once on fresh
worlds. The layer fails as rarely as a stiff hold whose joint motors are asked for 2.5 to 2.9
times the resistive heat, whether both are set for the lowest failure rate or for the least
heat that keeps it (1.9 to 4.7 over two fingertip models and two shapes; a proxy from joint
torque); a stiff hold given the layer's heat fails 6 percentage points more often. The stiff
hold squeezes twice as hard (1.3 times on real object shapes). Rules that spread a correction
over all fingers crush a second, uninvolved object in 46 to 86\% of episodes, bounded coupling
in about 5\%. A learned grip policy with the layer underneath fails as rarely as policies
without it at 1.6 to 2.0 times less grip, but only when also started at the layer's operating
point. The layer is worse when a pose must be held to a few millimetres.
\end{abstract}

\IEEEpeerreviewmaketitle

% Drawn at its final size (\textwidth) by figs/fig_scenes.py from renders in figs/scenes/.
\begin{figure*}[t]
  \centering
  \includegraphics{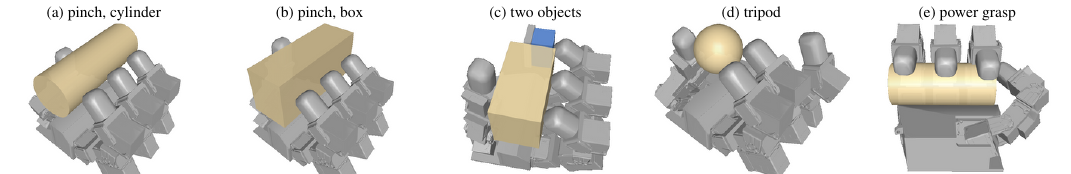}
  \caption{The simulated 16-joint hand in the scenes of Section~IV, each 50~ms after a push,
  held by the reflex layer. (a), (b)~The pinch of most experiments: the thumb against three
  fingers on a cylinder or a box. (c)~A second object (blue) between the ring finger and a rest
  fixed to the hand, which no disturbance of the first object touches. (d), (e)~Other grasps of
  the same hand, with the rules and parameters unchanged.}
  \label{fig:scenes}
\end{figure*}

\section{Introduction}
% Section 1: Introduction. Budget: 0.6 page.
% The wording of the claims is proposed and still to be confirmed (docs/rss_plan.md, "The edit
% after the review"). Every citation was checked against its source (docs/related_work.md, "Checked
% references").
A hand that holds an object is disturbed at its contacts. The object slips, the load changes
when it is lifted or bumped, friction drops, a joint delivers less torque than commanded. These
events unfold faster than a policy acts and at single contacts. Current practice handles them
in the policy. Learned policies are trained with domain randomization over the disturbances
they are meant to survive~\cite{andrychowicz2020learning,zakka2025playground}, and scripted and
learned controllers alike fall back on a grip force sized for the worst case. Both put a
contact-level problem into the slowest and most general part of the system. A policy that
outputs position targets at 12 to
20~Hz~\cite{andrychowicz2020learning,zakka2025playground} cannot answer a slip that develops between
two of its steps; it can only have been trained to squeeze in advance. And a grip sized for the worst case
is paid at every moment in which nothing happens: a motor that holds a torque turns it into
heat.

We argue that contact-level robustness should not be the policy's job, and that taking it
out of the policy lowers what a robot spends to hold and move what it holds. We place a reflex layer
between any policy and the hand. The upper layer states intent only: a reference posture,
a base grip force and a pose tolerance. Below it, identical local
units, one per finger, read their own contact (point, normal, slip) and correct the grip at
1~kHz. A fast loop under a slow policy is not new~\cite{xue2025reactive,romano2011human}. We ask
what such a loop may do. Its authority is bounded in three ways.
\emph{Vertically}: a correction must not change the object motion the upper layer intends.
\emph{Horizontally}: a disturbance is answered by the units physically coupled to it, within
budgets that follow from the contact structure, and by no others. \emph{Temporally}: the reflex
has a fixed structure, its few parameters adapt slowly and inside fixed limits, and the
rest is left to the upper layer.

Parts of this are classical. A squeeze that puts no net wrench on the object is internal-force
control in the null space of the grasp map~\cite{kerr1986analysis,buss1996dextrous}, usually
computed centrally~\cite{wimbock2012comparison,ke2026tacdexgrasp}. Adding grip where slip is
detected is a known reflex, for a gripper~\cite{romano2011human} and for each finger on its
own~\cite{wong2026calibration}. A slip-triggered squeeze in the null space of the grasp map,
run as a reflex layer under task-level control, has been shown on a tendon-driven four-finger
hand~\cite{ayral2026reactive}, and reflex channels have been placed under teleoperation and
vision-language-action policies on a parallel gripper~\cite{feng2026tactilereflex}. Physical
structure can also be given to the policy network itself~\cite{li2026physgraph,wei2025beyond}.
We claim none of these. Our claims are about the authority structure below the policy: which
units answer a disturbance, within what budget, what they report, and what the upper layer no
longer has to do. We state them as three hypotheses, each with a test that could refute it
(Section~II), and a method that realizes them from what the units sense at their own contacts,
without a model of the object (Section~III).

The evidence comes from simulation and is preliminary (Section~IV). Every experiment
was pre-registered, tuned on development worlds, frozen, and run once on fresh worlds. Both
halves of the horizontal bound held. For the whole layer the result is about cost: at equal
failure a tuned stiff hold asks its joint motors for 2.5 to 2.9 times the resistive heat and
squeezes about twice as hard, and given the layer's heat it fails more often. With learned
grip policies above it the saving in grip is 1.6 to 2.0 times once the learners get both
starting points. It is more robust only while the object rolls in the hand, with one of two
fingertip models. Several things we expected did not hold, and we report them with equal
weight. The hand is the first place we test the idea; the aim is limbs that hold and move
with less energy and more stability, and the decisive tests are planned (Section~V).

\section{Hypotheses}
% Section 2: Hypotheses. Budget: 0.4 page.
% First version of the text (2026-11-15). In the repository H1, H2, H3 are C1, C2, C3.
% The wording of H1 is proposed and still to be confirmed (docs/rss_plan.md, "Wording of C1").
Each hypothesis comes with the outcome that would refute it. A \emph{stiff hold} is the same
upper layer without reflexes: a fixed posture
and a fixed grip, given as a multiple (the safety factor) of the grip that just holds a nominal
object by friction.

\textbf{H1 (the layer).} Putting contact-level robustness below the policy lowers what
robustness costs. With the base grip of the reflex layer and the grip of the stiff hold chosen
by one rule, the reflex layer reaches the stiff hold's failure rate with much less motor heat
and grip force, and its failure rate depends little on the grip the upper layer commands. As
heat we take $\sum_j \int \tau_j^2\,dt$ over the joints, which is proportional to the copper
loss of identical motors that deliver those torques. H1 is refuted if the tuned reflex layer fails more
often than the tuned stiff hold by more than 3 percentage points, or if the stiff hold needs
less than 1.5 times the layer's heat or grip force.
H1 does not say that the layer fails less often than a well-tuned stiff hold. In its
decisive form the stiff hold is replaced by a learned policy trained with domain randomization:
H1 then holds only if the reflex layer lowers that policy's failure rate, or matches it at
lower force.

\textbf{H2 (the horizontal bound).} A correction is answered by all units physically coupled to
the disturbance and by none that are not; each half can fail alone. (a)~\emph{Balanced among
the coupled units.} A rule that lets every finger answer its own slip, or that adds the same
force everywhere, leaves a net force on the object. We predict that such rules lose the pose
of an object that can roll, that their gap to a balanced rule
grows with the number of fingers opposing the thumb, and that it vanishes with one finger
against one, where every rule is balanced by construction. (b)~\emph{Uncoupled units left
alone.} A rule that spreads a correction through the hand loads objects that the disturbance
never touched. H2 is refuted if a rule that lacks one of the two properties does as well as a
rule with both in the scene that tests that property.

\textbf{H3 (the temporal bound).} A few parameters per unit (stiffness, damping, force bias,
slip gain), adapted at 10 to 50~Hz against a local cost and kept inside fixed limits, recover
at least half of the performance lost to slow plant changes (friction drift, loss of
actuator gain, a degrading joint), without oscillation. H3 is refuted if less than half is
recovered, or if a parameter is driven to its limit and stays there. H3 is untested.

The vertical bound is a constraint of the method (Section~III-E), not yet a hypothesis: its
first test refuted the form we had specified (Section~IV-E), and the revised form is untested.

% Drawn at its final size (\columnwidth) from figs/fig_arch.tex; do not scale.
\begin{figure}[t]
  \centering
  \includegraphics{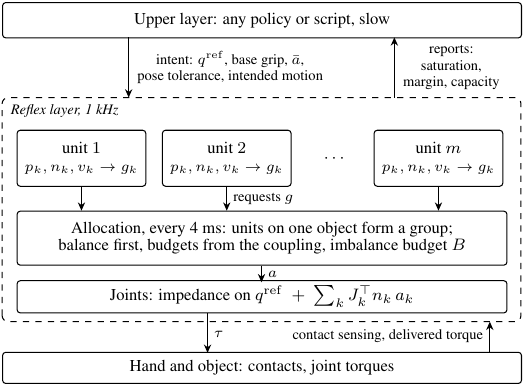}
  \caption{The reflex layer between an upper layer and the hand. The upper layer states
  intent and receives reports. Identical units turn the slip at their own contact into a
  request; the allocation decides which units answer it, within a budget.}
  \label{fig:architecture}
\end{figure}

\section{Method}
% Section 3: Method. Budget: 1.8 pages (with the architecture figure).
% Written 2026-11-15; III-E rewritten 2026-11-16 after the rolling experiment refuted the
% residual form. The wording of the levels (III-D) and the revised vertical bound (III-E) are
% proposed and still to be confirmed (docs/rss_plan.md, decisions 1 and 2). Every statement
% about the controller is taken from src/controllers.py and src/sensing.py as frozen.
\subsection{Interface}
The upper layer runs at its own rate and states intent, nothing else (Fig.~\ref{fig:architecture}):
a reference posture $q^{\mathrm{ref}}$; a base grip force, split equally over the units on
each side of the opposition and written into $q^{\mathrm{ref}}$, so that the joint impedance
presses each fingertip with its share; a base authority $\bar a$, the normal force one unit
may add on its own; a pose tolerance, which the layer converts into an \emph{imbalance budget}
$B$, the net force the reflexes may leave on the object; and the motion of the object in the
hand that it intends, zero in every experiment of Section~IV. Below the interface each joint
runs an impedance law, and the reflex adds torque to it:
\begin{equation}
\tau = K_p\,(q^{\mathrm{ref}} - q) - K_d\,\dot q + \sum\nolimits_k J_k^{\top} n_k\, a_k .
\label{eq:torque}
\end{equation}
For unit $k$, $n_k$ is the contact normal pointing into the object, $J_k$ the Jacobian of its
contact point and $a_k \ge 0$ the normal force it is allocated. The reflex only ever adds
normal force. Equation~(\ref{eq:torque}) runs at 1~kHz; $a$ is renewed every 4~ms.

\subsection{The local unit}
There is one unit per finger, and all units are identical: the same gain, dead band and base
authority, with nothing set per finger or per hand. A unit reads its own contact only: the
contact point $p_k$, the normal $n_k$, the tangential slip velocity $v_k$, and, from its own
joint angles, its contact Jacobian $J_k$. It turns slip into a request for normal force,
\begin{equation}
\dot g_k = k_s \left[\,\|\tilde v_k\| - v_0\right]_+ - g_k / T, \qquad 0 \le g_k \le \bar a ,
\label{eq:unit}
\end{equation}
where $\tilde v_k$ is the slip velocity low-passed over about 3~ms, $v_0 = 2$~mm/s a dead
band and $T = 2$~s the time over which a request relaxes. A unit that loses its contact
reaches back along its last normal (its request grows at 30~N/s for 0.1~s), then leaves the
allocation and pushes with its own relaxing request. The request knows nothing of the other
fingers, the object or the task.

\subsection{Who answers: balance first}
The rules we compare differ only in the map from the requests $g$ to the allocation $a$.
Independent fingers (B) set $a = g$. Global coupling (C) gives every unit the largest
request. Tree-hop (D) spreads a request to the neighbours in the kinematic tree. The other two
rules use the contacts. The units that touch the same object form a group of $m$ units. Let
\begin{equation}
G = \left[\begin{array}{ccc} n_1 & \cdots & n_m \\ (p_1 - \bar p)\times n_1/\ell & \cdots & (p_m - \bar p)\times n_m/\ell \end{array}\right]
\label{eq:grasp}
\end{equation}
map their normal forces to the net wrench on that object, with $\bar p$ the mean contact
point and $\ell = 5$~cm a length that scales moments against forces. For a vector of lower bounds
$l$, the \emph{balanced completion}
\begin{equation}
C(l) = \arg\min_{a \,\ge\, l}\; \|G a\|^2 + \varepsilon \|a\|^2
\label{eq:completion}
\end{equation}
is the smallest squeeze that contains $l$ and leaves no net wrench on the object. This is
internal-force control~\cite{kerr1986analysis,buss1996dextrous}, here computed from the
units' own contact points and normals and not from a model of the object. Contact coupling
(E0) allocates $C(g)$ with each unit clipped at its own authority and torque headroom. It therefore serves every
request, also one that the opposing units can no longer balance, and the unbalanced remainder
moves the object. The rule we propose (E1) puts balance first:

\emph{1) Budgets follow the coupling.} The budget vector is $b = C(\bar a \mathbf{1})$. A
thumb opposing three fingers receives about three times the base authority, since balancing
them takes that.

\emph{2) Ideal answer.} $a^{\ast} = C(g)$, without limits.

\emph{3) Balance first.} Unit $k$ can deliver at most $c_k = \min(h_k, b_k)$, where $h_k$ is
the normal force its joints can still add within their torque limits. The whole answer is
scaled, $a^{\mathrm{bal}} = s\,a^{\ast}$ with $s = \min(1, \min_k c_k / a^{\ast}_k)$. No unit
is served beyond what the units coupled to it can balance.

\emph{4) Imbalance budget.} Only then may a unit get more of its request:
$a = a^{\mathrm{bal}} + t\,e$ with $e = \min(g - a^{\mathrm{bal}}, c - a^{\mathrm{bal}})_+$
and the largest $t \in [0,1]$ that keeps the net object force within $B$.

\emph{5) Reports.} If $s < 1$ the layer reports that the weaker side is saturated, and which
unit limits it; if $t < 1$, that the pose tolerance is used up; and always a
margin, $1 - \max_k a^{\ast}_k / c_k$.

A unit that is alone on an object answers its own request. The budget $B$ follows from the
pose tolerance at about 0.7~mm of object shift per newton of unbalanced force, a slope
measured on the cylinder. Unless stated otherwise the experiments use $B = 3$~N and
$\bar a = 6$~N.

Which units share an object need not be given: we take the partition of the touching units
that minimizes the summed squared net wrench per group, leaving out the net force along the
load direction measured by a hand accelerometer. It has no threshold and needs each
fingertip's three-axis contact force.

\subsection{Levels}
A disturbance should be absorbed at the lowest level that can absorb it. A finger cannot make
up a weak joint with its other joints: at a given posture $\tau = J^{\top} f$ fixes them once
the fingertip force is given. In the hierarchy we built (E2), \emph{each level reports what it
can still deliver, and the level above allocates within that.} A joint reports when its ratio
of delivered to commanded torque, low-passed over 30~ms, falls below one half; a finger
replaces $c_k$ by the normal force it can still deliver and reports the part $d_k$ of its base
force it no longer applies; the group minimizes $\|G(a - d)\|$ in (\ref{eq:completion}), so
the other units re-balance what the weak one lost.

\subsection{The vertical bound}
A correction must not change the object motion that the upper layer intends. With an intended
motion of zero any slip is a deviation and (\ref{eq:unit}) applies as it stands. For motion in
the hand we first let a unit react to the difference between the object's motion at its
contact and the motion the stated intent implies there. Section~IV-E shows that this is wrong:
when the fingers lag their reference the difference is their own tracking error, which no
added normal force corrects. We now propose that a unit reacts only to the relative slip at
its contact that the intent does not account for. For a roll that is (\ref{eq:unit}) as it
stands; the intent matters only where slip itself is intended (Section~V).

\subsection{Slow bounded adaptation}
The structure of (\ref{eq:torque}) to (\ref{eq:completion}) is fixed. What may change is a
small set of parameters per unit: joint stiffness and damping, a force bias, and the slip
gain $k_s$. They are to be adapted at 10 to 50~Hz against a local cost that includes slip,
grip force and joint effort, each parameter confined to a fixed interval. This part is
designed and not yet built; it is the subject of H3.

%FIG-C2-BEGIN
% Drawn at its final size (\textwidth) by figs/fig_c2.py; do not scale.
\begin{figure*}[t]
  \centering
  \includegraphics{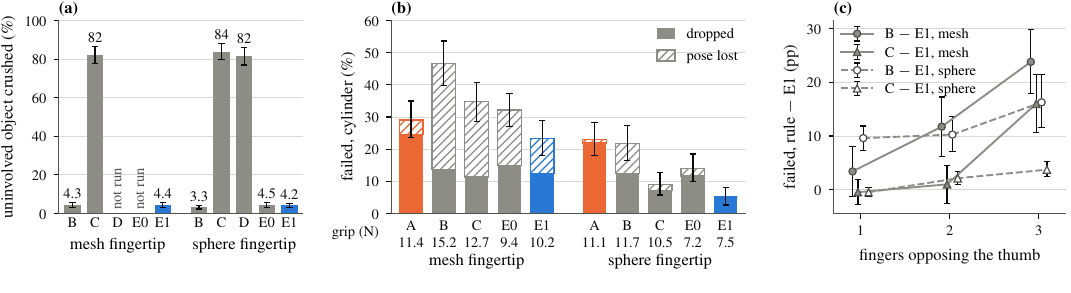}
  \caption{Which units answer a disturbance (H2). (a)~Share of episodes in which a second,
  uninvolved object is crushed, for rules that spread a correction over all fingers (C, global
  coupling; D, tree-hop) and rules that keep it to the coupled units (B, independent fingers;
  E0, contact coupling; E1, balance first). (b)~A cylinder lifted and carried, shaken or turned:
  failed episodes, dropped (solid) and pose lost (hatched), for a stiff hold at four times the
  base grip (A) and four reflex rules at equal base grip and gain; median grip force under each
  bar. (c)~The gap between the unbalanced rules and E1 on the cylinder against the number of
  fingers opposing the thumb. Whiskers: 95\% bootstrap intervals over worlds (200 in (a), 100 in
  (b), (c)). Mesh: the hand's collision mesh as fingertip; sphere: a 13~mm sphere.}
  \label{fig:c2}
\end{figure*}
%FIG-C2-END

% The figure of the two grip frontiers (figs/fig_c1_*.pdf, A9) is left out of this draft for
% space; the text gives its numbers. To restore it, take the block from git history (paper/text-1).

% Drawn at its final size (\columnwidth) by figs/fig_heat.py; do not scale.
\begin{figure}[t]
  \centering
  \includegraphics{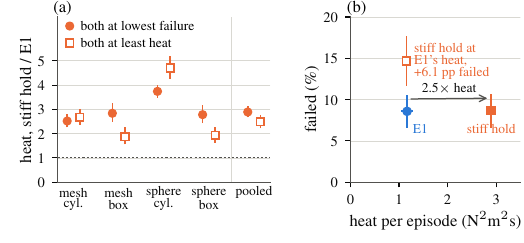}
  \caption{What robustness costs in motor heat (H1). (a)~Heat of the tuned stiff hold over
  the layer's, both tuned by one rule for the lowest failure rate (filled) or the least heat
  within 1~pp of it (open); two runs, each on fresh worlds (100 per panel), failure equal
  within 0.5~pp pooled. (b)~The second run, pooled, with the stiff hold also at about the
  layer's heat. Whiskers: 95\% bootstrap intervals over worlds.}
  \label{fig:heat}
\end{figure}

\begin{table*}[t]
  \caption{Frozen runs, each pre-registered and run once on fresh worlds of its own (100 per
  shape; roll runs: 100 cylinder worlds; other grasps and real shapes: 200
  per grasp type). Episodes are simulated. ``Held'': registered tests whose outcome was as
  hypothesized.}
  \label{tab:runs}
  \centering
  \footnotesize
  \setlength{\tabcolsep}{3pt}
  \begin{tabular}{@{}lrl@{\hspace{10pt}}lrl@{\hspace{10pt}}lrl@{}}
    \hline
    Run & Episodes & Held & Run & Episodes & Held & Run & Episodes & Held \\
    \hline
    Lift, carry, shake, turn & 28,605 & 2 of 3 &
    Grip frontier, force limit & 159,000 & 8 of 16 &
    Learned upper layer & 78,000 & 8 of 18 \\
    Degraded sensing & 53,000 & 8 of 8; 4 of 8$^a$ &
    Equal tuning budget & 96,000 & 10 of 10 &
    The same, two starts & 63,000 & 12 of 12 \\
    Finger count, drop-out & 57,000 & 4 of 6 &
    Roll, intent stated & 52,600 & 2 of 10 &
    Other grasps, same hand & 117,000 & 4 of 6 \\
    Hierarchy (joint fault) & 25,400 & 3 of 4 &
    Roll, no intent & 30,600 & 5 of 5 &
    Pinch, real object shapes & 29,550 & 4 of 5 \\
    Six contact settings & 132,000 & 12 of 12; 4 of 6$^b$ &
    Roll under ten conditions & 71,500 & 14 of 23 &
    Motor heat, lowest failure & 18,000 & 6 of 6 \\
    Core tests, sphere & 189,400 & 39 of 40 &
    H2 at H1's base grip & 236,000 & 16 of 16 &
    Motor heat, least heat & 25,500 & 8 of 8 \\
    \hline
  \end{tabular}\\[2pt]
  {\footnotesize $^a$Against independent fingers; against the stiff hold. $^b$H2; H1.}
\end{table*}

\section{Preliminary experiments}
% Section 4: Preliminary experiments. Budget: 1.5 pages (with the two data figures and the table).
% Written 2026-11-15. Every number is from a committed report of a frozen run; where each one
% comes from is listed in docs/rss_plan.md, "Numbers in the text". H1, H2 are C1, C2.
\subsection{Protocol}
All experiments are in simulation~\cite{todorov2012mujoco} with a model of a 16-joint
hand~\cite{shaw2023leap} (Fig.~\ref{fig:scenes}) whose thumb opposes three fingers on a box or a cylinder. A
\emph{world} fixes the shape, the mass (50 to 300~g), the friction coefficient (0.3 to 0.9)
and the direction of gravity. The upper layer is scripted. It lifts the object off a support
that gives way within 0.4~s, then carries it, shakes it or turns the hand. Each of the three
motions is run with five disturbance cases (a push, a drop of friction, a step in mass, a
joint that loses most of its torque, or none): 15 episodes per world. An episode fails
when the object is dropped or leaves its pose in the hand by more than 15~mm or 15$^\circ$.
Differences are paired over the same worlds, with 95\% bootstrap intervals over worlds. Reflex rules run at equal gain
($k_s = 6000$~N/m) and equal base grip unless both are tuned.

Hypotheses, tests and margins were written down first, the method was tuned on development
worlds, the code frozen, and each experiment run once on fresh worlds (Table~\ref{tab:runs}).
The core experiments use two fingertip models, because the first shaped the results: the
hand's collision mesh, whose contact normal jumps over its edges, and a 13~mm sphere.

\subsection{H2: which units answer}
\emph{Uncoupled units left alone} (Fig.~\ref{fig:c2}a). With a second object held by one
finger against a rest, the two rules that spread a correction through the hand crush it in
82 to 84\% of episodes; the rules that keep a correction to the coupled units do so in 3 to
5\%, also with the grouping estimated from the fingers' own forces. At three times the base
grip the spreading rules crush it in 46 to 51\%, the others in at most 6\%.

\emph{Balanced among the coupled units} (Fig.~\ref{fig:c2}b, c). On the cylinder, at equal
base grip and gain, E1 fails 23, 11 and 9 percentage points (pp) less than independent
fingers, global coupling and contact coupling with the mesh fingertip, and 17, 4 and 9~pp
less with the sphere. With every rule at its own tuned base grip the leads are 17, 15 and
8~pp (mesh) and 12, 3 and 6~pp (sphere). The gap to independent fingers grows with the
number of fingers opposing the thumb, from 3 to 24~pp (mesh) and 10 to 16~pp (sphere), and E1
and global coupling coincide with one finger against one. Against independent fingers the lead
survives slip noise, tactile delay and biased normals and contact points, alone and together.
On the box the reflex rules stay within 1 to 5~pp of each other.

\emph{Other grasps of the same hand}, nothing retuned (sphere fingertip; four of six tests
held). With the same pinch on eight objects of 30 to 70~mm E1's leads are 12, 9 and 5~pp, and
on a three-finger tripod 1 to 2.4~pp. Under a power grasp, where the palm carries 29\% of the
contact force and is not a unit, the four rules fail within 1~pp of each other (the test for
tripod and power grasp is not shown): the object turns inside the wrap whatever the squeeze.

\emph{Real object shapes}, nothing retuned (sphere; four of five tests held): the pinch on
17 object meshes~\cite{fang2020graspnet} in dataset grasps for this
hand~\cite{zhang2024dexgraspnet}. E1 fails 18~pp less than contact coupling and 38~pp less
than the other two rules, which lose the pose in a third of undisturbed episodes, and as
rarely as a stiff hold tuned on these objects that squeezes 1.3 times as hard (registered:
1.5).

\subsection{H1: what the layer buys}
\emph{Motor heat} (Fig.~\ref{fig:heat}). With both controllers at the settings one rule chose
for the lowest failure rate on development worlds, they fail equally often on fresh worlds
($+0.4$~pp, interval $-0.6$ to $+1.3$; margin 3~pp) and the stiff hold's heat is 2.89 times
E1's (2.67 to 3.15; 2.5 to 3.7 per panel; six of six tests held). Heat grows with the square
of the squeeze and both failure curves are flat near their optimum, so we repeated the
comparison on other fresh worlds with each controller at its least-heat setting within 1~pp
of the best development failure rate, by a rule fixed beforehand for both: equal failure
($-0.1$~pp, $-1.0$ to $+0.8$) at 2.48 times the heat (2.23 to 2.78; 1.9 to 4.7 per panel),
and a stiff hold given E1's heat fails 6.1~pp more ($-7.7$ to $-4.7$; eight of eight held).
Mechanical work is 0.06 to 0.07~J per episode for both: the saving is holding torque. Most of
E1's heat comes with disturbances; without one the ratio is 3.3 to 3.8. On the mesh cylinder
alone equal failure is not shown on either set of worlds.

\emph{Grip force.} With the stiff hold over nine safety factors and E1 over seven base grips,
tuned by the same rule, E1 fails as rarely (pooled $-0.2$~pp, $-1.1$ to $+0.7$) while the
stiff hold squeezes 1.8 to 2.3 times as hard. Over an eightfold range of base grip E1's failure
rate moves by 1 to 4~pp, the stiff hold's by 13 to 43~pp over a fourfold range.

\emph{What did not hold.} At its lowest base grip E1 is 2 to 3~pp behind the best stiff
hold in three of four panels. Its peak force is not lower, and under a known force limit a
stiff hold tuned to it failed 4.5 to 6.7~pp less. With a pose tolerance of 3 to 4~mm the tuned
stiff hold is 3 to 6~pp ahead (not registered): a reflex answers slip that has begun.

\emph{A learned upper layer.} Grip policies trained by proximal policy
optimization~\cite{schulman2017proximal} (one command per finger at 25~Hz, disturbances
randomized, with or without touch or the layer) stayed near where training started them.
Started at the tuned stiff hold, the layer under them lowered failure by 0 to 1.5~pp at 7 to
10\% more grip (8 of 18 tests held). Given the layer's base grip as a second start, the learner
with the layer kept it and failed as rarely as the others ($-0.7$ to $0.0$~pp) at 1.6 to 2.0
times less grip, touch or not (12 of 12 held).

\subsection{Faults, sensing and the reports}
With a finger dropping out, E1 fails 17~pp less than independent fingers (mesh). With a
load-bearing joint at a tenth of its torque it is 14~pp worse than a stiff hold of its grip,
allocating force to a finger that cannot deliver it; the hierarchy of Section~III-D removes
10~pp of that (with the sphere the fault hardly hurts E1, and the hierarchy costs 4~pp). With
the mesh fingertip, 5~ms of tactile delay or a 10$^\circ$ normal bias remove E1's lead over a
stiff hold of its grip: the mesh's normal jumps by 7 to 38$^\circ$ as contact points come and
go, and the reflex pushes the wrong way. With the sphere a 10~ms delay costs 0.9~pp, not 8.7.
A sensor has to give the push direction within 5 to 10$^\circ$ of the normal. A scripted
response to the layer's reports did not beat the same response at random times.

\subsection{An intended roll in the hand}
The upper layer rolls the cylinder by 20$^\circ$; disturbances arrive in mid-roll. Stating the
intent in the first form of Section~III-E made the reflex squeeze more (two of ten tests held).
The unit of (\ref{eq:unit}), told nothing, then failed 8.5~pp less than the tuned stiff hold
with the sphere fingertip ($-11.5$ to $-5.8$; five of five held) and rolled as far. The lead
stayed under degraded sensing, four other contact settings and a 35$^\circ$ roll, not for a
10$^\circ$ roll (14 of 23 held); the grip saving did not hold up. With the mesh every tuned
controller fails about half the episodes.

\section{Planned experiments}
% Section 5: Planned experiments. Budget: 0.5 page.
% Written 2026-11-15. Follows the roadmap of the project (Step 2, Step 3, B, C.2).
\emph{A learned policy that moves the fingers (decides H1).} We will train a policy with
position targets for all joints~\cite{andrychowicz2020learning,zakka2025playground}, from
scratch, with and without the reflex layer, with task success and motor heat in its
objective, also with the mesh fingertip and degraded sensing. H1 is refuted if such a policy
alone reaches the layer's failure rate at its heat.

\emph{The reflex at real latency.} Tactile slip is detected after about 20~ms on
hardware~\cite{ayral2026reactive}; our sensing tests stop at 10~ms and the reflex runs at
1~kHz. We will run the layer at the rates and delays of real sensors and servos.

\emph{Slow bounded adaptation (H3)} under friction drift, loss of actuator gain and a
degrading joint, with the fault modes and the learned residual policy
of~\cite{deng2026residual} as the baseline. \emph{The revised vertical bound} on an intended
slide. \emph{Generality}: a second hand, not retuned, and the palm as a unit.

\emph{Beyond the hand.} The three bounds carried to the limbs of a humanoid robot, where a
unit sets stiffness, damping and a feedforward force instead of only adding normal force,
with motor heat, falls and tracking error as outcomes: in simulation first, and on the robot
after the hand's open tests.

\section{Limitations}
% Section 6: Limitations. Budget: 0.2 page.
% Written 2026-11-15.
All results are from simulation, with one hand, primitive objects (meshes for one grasp
type) and an upper layer that is scripted or learns only a grip per finger. Contact is read
from the simulator; one fingertip model produced artefacts behind most of the pose loss on the
cylinder. The authority bound is soft (exceeded in 0.1 to
1.6\% of episodes). Heat is a proxy from the torques of ideal actuators, not measured power: a
geared servo carries part of a static load on friction and draws a standing current. It bears
on the hand's thermal limit, not a robot's battery, and was not measured on real shapes, under
degraded sensing or with a learned upper layer. H3 has no results.

% End of content: the check reads this label's page (at most 5).
\label{endofcontent}

%% Use plainnat to work nicely with natbib.
\bibliographystyle{plainnat}
\bibliography{refs}

% Measurements read by `make check`.
\typeout{CHECK textwidth=\the\textwidth}
\typeout{CHECK columnwidth=\the\columnwidth}

\end{document}